\documentclass[10pt,twocolumn,letterpaper]{article}

\usepackage[pagenumbers]{cvpr} 

\usepackage{microtype}

\renewcommand{\paragraph}[1]{\vspace{.5em}\noindent\textbf{#1.}}

\usepackage{xspace}
\newcommand{\our}{TePIC\xspace}

\usepackage[T1]{fontenc}    

\definecolor{cvprblue}{rgb}{0.21,0.49,0.74}
\usepackage[pagebackref,breaklinks,colorlinks,allcolors=cvprblue]{hyperref}
\usepackage{amsmath}
\usepackage{amssymb}
\usepackage{graphicx}
\usepackage{subcaption}
\usepackage{algorithm}
\usepackage{algpseudocode}
\def\confName{CVPR}
\def\confYear{2027}
\title{\our{}: Text-Driven Prototypes for Image Classification}

\author{%
\textbf{Magdalena Tr\k{e}dowicz}$^{1,2}$ \qquad
\textbf{Piotr Borycki}$^{1,2,4}$ \qquad
\textbf{Jacek Tabor}$^{1,3}$ \\
{\tt\small magdalena.tredowicz@doctoral.uj.edu.pl} \quad
{\tt\small piotr.borycki@doctoral.uj.edu.pl} \quad
{\tt\small jacek.tabor@uj.edu.pl} \\[6pt]
\textbf{\L{}ukasz Struski}$^{1}$ \qquad
\textbf{Pawe\l{} Batorski}$^{5}$ \qquad
\textbf{Przemys\l{}aw Spurek}$^{1,4}$ \\
{\tt\small lukasz.struski@uj.edu.pl} \quad
{\tt\small pawel.batorski@hhu.de} \quad
{\tt\small przemyslaw.spurek@uj.edu.pl} \\[8pt]
\begin{tabular}[t]{c}\scriptsize
$^{1}$Faculty of Mathematics and Computer Science, Jagiellonian University \quad
$^{2}$Doctoral School of Exact and Natural Sciences, Jagiellonian University \\
\scriptsize $^{3}$Centre for Credible AI, Warsaw University of Technology \quad
$^{4}$DEAS Research Institute \quad
$^{5}$Heinrich Heine University D\"usseldorf
\end{tabular}
}

\newcommand{\figdir}{CVPR2027/figures/}
\newcommand{\QI}[1]{\includegraphics[width=\textwidth,height=0.215\textheight,keepaspectratio]{\figdir #1}}

\newcommand{\USI}[2]{%
  \begin{subfigure}[t]{0.49\textwidth}
    \centering
    \includegraphics[width=\linewidth,height=0.205\textheight,keepaspectratio]{\figdir user_study_images/p#2.jpg}
    \caption*{Example #1}
  \end{subfigure}}
\newcommand{\StudyFig}[9]{%
  \begin{figure*}[t]
    \centering
    #1
    \USI{1}{#4}\hfill\USI{2}{#5}\par\vspace{3pt}
    \USI{3}{#6}\hfill\USI{4}{#7}\par\vspace{3pt}
    \USI{5}{#8}\hfill\USI{6}{#9}
    \caption{#3: the six examples, as shown to participants.}
    \label{fig:us_#2}
  \end{figure*}}

\begin{document}
\twocolumn[{%
  \renewcommand\twocolumn[1][]{#1}%
  \maketitle
  \begin{center}
    \centering
    \captionsetup{type=figure}
    \includegraphics[width=\textwidth]{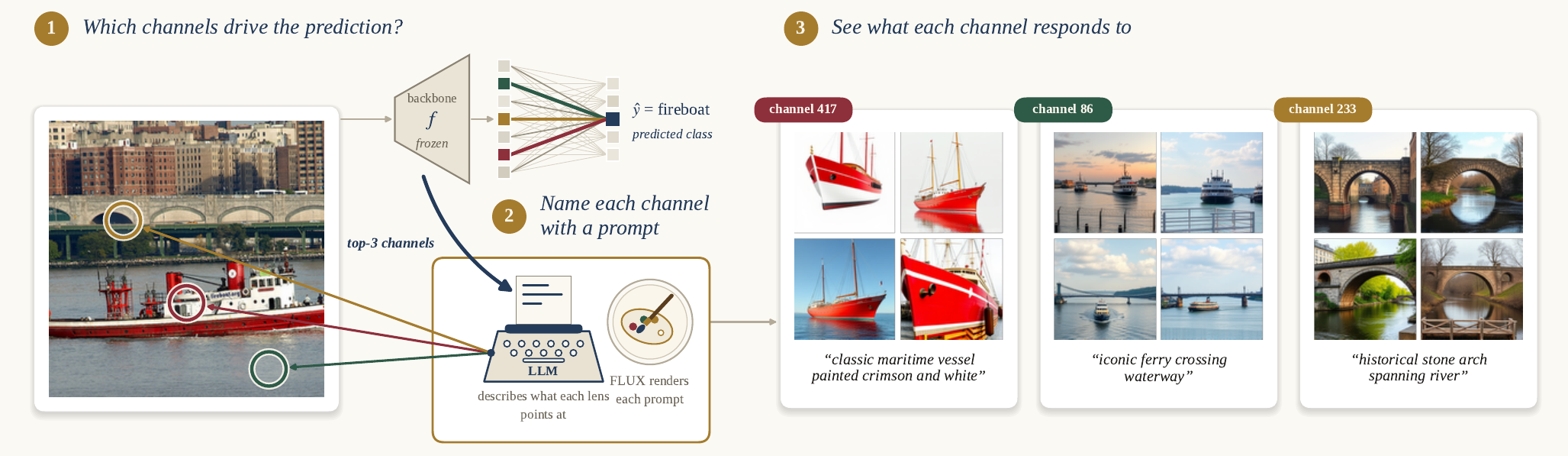}
    \captionof{figure}{\textbf{\our{} discovers and names the visual concepts encoded by individual channels of a classifier.} Given an input image, it identifies the top-$K$ channels relevant to the predicted class, assigns each a human-readable text prompt, and generates corresponding visual prototypes with FLUX. This links channel activations to interpretable visual concepts.}
    \label{fig:teaser}
  \end{center}
}]

\begin{abstract}
    Prototype-based post-hoc methods explain image classifiers by showing visual examples. Recent generative variants synthesize these prototypes by optimizing continuous embeddings that condition a text-to-image model. The resulting prototypes are images without textual description, so the viewer must infer which attribute the prototype represents. The optimized embeddings cannot be directly read. We introduce \our{}, a framework that replaces continuous latent vectors with short text prompts generated by a language model. A frozen text-to-image model renders prompt, and the classifier scores the rendered images. The prompt is rewarded only if its images activate the target channel strongly and the other selected channels weakly. Each prompt is therefore both the name of a concept and the exact condition that produces its prototype. Since token sampling is not differentiable, we train the language model with group-relative reinforcement learning. Across vision benchmarks, \our{} matches baseline accuracy and provides more informative explanations. Unlike prior methods, which attach text to a prototype post-hoc, \our{} produces prototypes in which the text directly generates the corresponding images. These findings demonstrate that discrete language policies can replace latent spaces that humans cannot interpret and deliver faithful, text-based visual explanations. Code is available at \url{https://github.com/gmum/TePIC}.
\end{abstract}

\section{Introduction}

Post-hoc attribution methods such as Grad-CAM~\cite{gradcam} and LRP~\cite{lrp} identify the image regions that contribute to a classifier's prediction. They indicate \emph{where} the evidence lies, but not \emph{what} the evidence is. A saliency map on the head of a bird may reflect the shape of the beak or the texture of the feathers. The map alone does not distinguish between these alternatives.

Prototype-based methods give a more specific answer. ProtoPNet~\cite{protopnet} and its successors~\cite{protopool,prototree,pipnet} compare image parts with learned prototypes and follow the ``this looks like that'' principle. These models require a dedicated architecture and cannot explain an existing classifier. Recent work moves prototypes to pretrained classifiers. InfoDisent~\cite{infodisent} disentangles the final layer of a pretrained backbone with an information bottleneck. EPIC~\cite{epic} keeps the classifier frozen and retrieves image patches from the training set that activate a channel with high purity, so it requires access to the classifier's training data. ProDG~\cite{prodg} removes this requirement. It optimizes continuous text embeddings of a frozen text-to-image model so that the generated images activate a target channel with high purity.

All of these methods give an image as the final explanation. However, there is no information stating which of its exact properties the channel detects. One prototype can show an object, a texture, a color, and a shape at the same time. The relevant property has to be guessed by the user, consequently making it uncertain. Cognitive psychology suggests that this is a missed opportunity. People process and remember information better when it is presented in both a visual and a verbal form~\cite{paivio,clark1991}. In ProDG the generator works directly on the continuous embedding space, not its corresponding text. Optimization moves this embedding away from its initialized class-name anchor, so the final prototype has no readable description. The caption can be obtained using a vision-language model after generation, but the caption might not accurately represent the exact concept that the classifier's channel represents. 

In this work we make the text description the object of optimization. We introduce \our{}, a framework in which a language model writes one short concept prompt for each channel that supports the prediction. A frozen text-to-image model renders each prompt, and the classifier scores the rendered images. A prompt receives a high reward only if its images activate the target channel strongly and the remaining channels have low activations. Consequently, the same text is therefore both the name of the concept and the conditioning that generates its prototypes, see Fig.~\ref{fig:teaser}. Since token sampling is not differentiable, a small language model is trained using the group-relative reinforcement learning (GRPO~\cite{grpo}). All the remaining parts including the classifier and text-to-image model remain frozen.

Our main contributions are as follows:
\begin{itemize}
    \item We introduce prototypes for post-hoc explanation: each prototype is a text prompt together with the images it generates. To our knowledge, \our{} is the first prototype method in which the text produces the prototype and is verified against the classifier, rather than being attached to a fixed prototype post-hoc.

    \item We replace the optimization of continuous generator embeddings with a language policy that writes discrete prompts. The classifier stays frozen, and its training data is not needed.
    
    \item We define a generative purity reward that uses the classifier itself to measure whether a prompt isolates one channel. A leakage term penalizes prompts that also activate the other selected channels.
    
\end{itemize}

\begin{figure*}[!t]
  \centering
  \includegraphics[width=\textwidth]{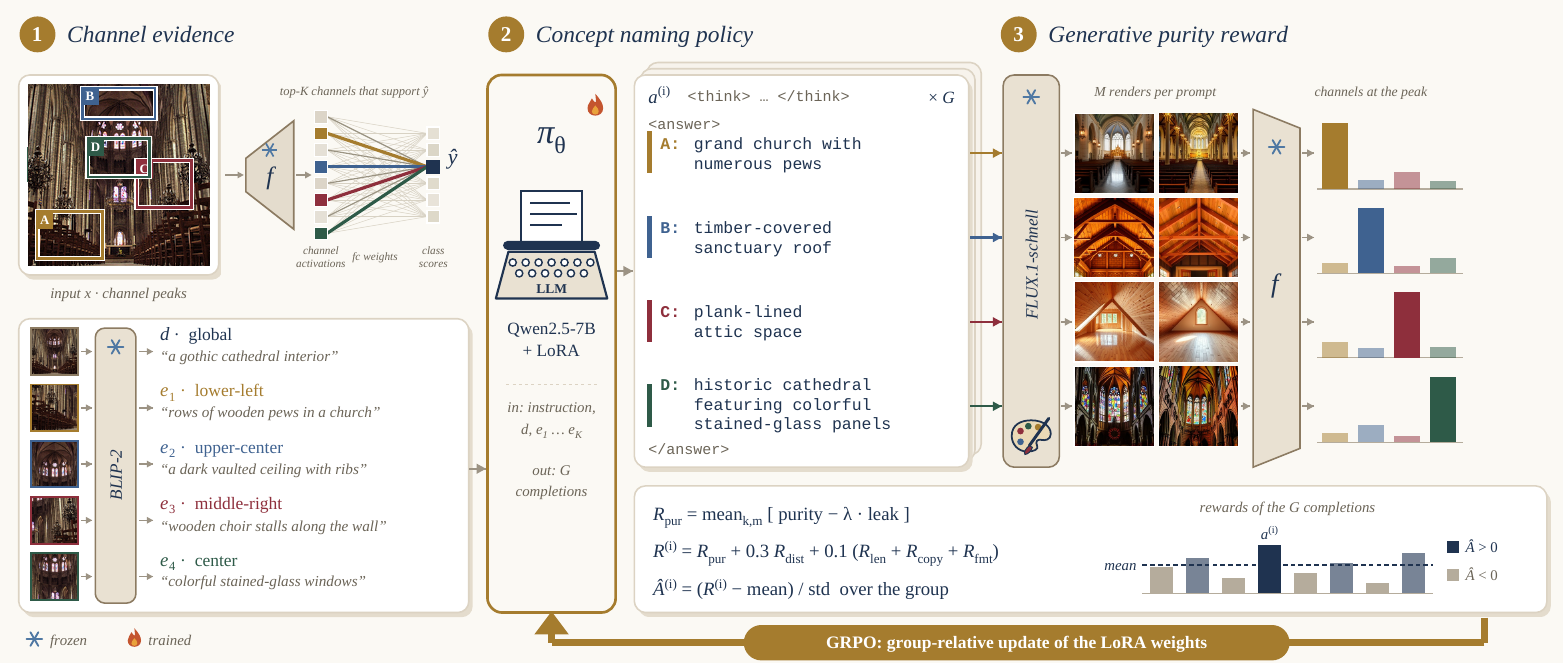}
  \caption{\textbf{Overview of \our{}.} (1)~For the top-$K$ channels of the prediction, BLIP-2 captions a crop around each activation peak and the full image. (2)~The policy $\pi_\theta$ reads this evidence and samples $G$ completions, each with one prompt per channel. (3)~FLUX renders each prompt, and the frozen classifier $f$ measures the channel activations at $p^\ast$ (boxes). A prompt is rewarded when its target channel dominates its siblings (bars). Rewards are normalized within the group, and GRPO updates the LoRA weights of $\pi_\theta$.}
  \label{fig:overview}
  \vspace{-0.15cm}
\end{figure*}

\section{Related Work}

\paragraph{Post-hoc attribution}
Attribution methods assign an importance score to each input feature or region. LIME~\cite{lime} and SHAP~\cite{shap} estimate feature importance through local surrogate models and Shapley values, respectively. Grad-CAM~\cite{gradcam} weights the final feature maps by the gradients of the class score, while LRP~\cite{lrp} propagates relevance scores layer by layer back to the input. These methods are computationally efficient and architecture-agnostic. However, existing works show that some saliency maps change little when the model weights are randomized~\cite{sanity}. Moreover, all of these methods produce spatial maps, which localize evidence without identifying the concept behind it.

\paragraph{Prototype-based explanations}
ProtoPNet~\cite{protopnet} classifies an image by the similarity of its patches to learned prototypical parts. ProtoPool~\cite{protopool} assigns prototypes to classes with a differentiable mechanism, ProtoTree~\cite{prototree} arranges them in a decision tree, and PIP-Net~\cite{pipnet} uses self-supervised pretraining so that its prototypes better match human perception of similarity. These models are interpretable by design, but they require dedicated architectures and cannot explain a classifier that has already been trained. InfoDisent~\cite{infodisent} instead operates on the feature space of a pretrained CNN or ViT. It enforces sparse channel activations with an information bottleneck. While it keeps most of the learned weights, its accuracy can differ from that of the original model, because it trains a new classification head. To preserve the exact predictive capabilities, EPIC~\cite{epic} keeps the classifier frozen and introduces the channel purity measure paired with disentanglement module, that is used to retrieves prototypes from a training dataset. ProDG~\cite{prodg} uses a similar disentanglement mechanism, but learns a concept bank containing a collection of continuous embeddings conditioning the generative model instead of retrieval. It requires no data, but its prototypes have no textual form. 

\paragraph{Language descriptions of visual features}
A separate direction of work names what individual units encode. Network Dissection~\cite{netdissect} matches hidden units of CNNs to concepts from a densely labeled dataset with a fixed vocabulary. MILAN~\cite{milan} generates a description of a neuron from the exemplar set of image regions that activate it most strongly. CLIP-Dissect~\cite{clipdissect} uses CLIP to match neuron activations to concepts from a text vocabulary. Label-free concept bottleneck models~\cite{lfcbm} obtain concepts from a large language model and train a new bottleneck layer to predict them. Each of these methods derives a description from real images and does not check whether the description, used as a generation prompt, reproduces the activation. Feature visualization~\cite{olah2017feature} synthesizes inputs by gradient ascent on a unit, but the resulting images often differ strongly from natural images and have no corresponding text. In \our{}, the text conditions the generation, and the classifier response to the generated images determines the reward for the text.


\paragraph{Prompt optimization and reinforcement learning}
Textual inversion~\cite{textualinversion} learns a continuous embedding for a visual concept. As in ProDG, the result has no readable form. RLPrompt~\cite{rlprompt} optimizes discrete prompts with reinforcement learning, and Promptist~\cite{promptist} trains a language model to rewrite prompts for text-to-image models under an aesthetic and relevance reward. DDPO~\cite{ddpo} applies reinforcement learning to the diffusion model itself. GRPO~\cite{grpo} estimates advantages by normalizing rewards within a group of samples, so it requires no learned value function. We apply GRPO to the language model that writes the prompts and keep the image generator frozen. Unlike the rewards above, \our{} measures neither aesthetics nor text-image agreement. It comes from the channel activations of the classifier under explanation.


\section{\our{}: Text-Driven Generative Prototypes}
\label{sec:method}

\paragraph{Overview and Motivation}
Post-hoc, prototype-based explanations visualize what a classifier channel responds to, but often leave its underlying feature ambiguous. However, a prototype may combine an object, its texture, and its pose, leaving the viewer to infer which aspect drives the channel. Captioning it with a vision-language model does not resolve this ambiguity: the caption describes the image but is neither conditioned on nor verified against the channel response. Similarly, optimizing continuous generator embeddings provides no directly interpretable description.

We instead optimize the concept name itself. For each selected channel, a language model generates a short text prompt that serves both as a human-readable description and as the condition for a frozen text-to-image generator. The generated images are evaluated by the explained classifier, rewarding prompts that selectively activate their target channels.

\our{} consist of three components: (1) a Concept Naming Policy, based on LoRA-adapted Qwen2.5-7B, which maps local visual evidence to typed prompts for the top-$K$ channels; (2) a Generative Purity Reward, which scores FLUX-generated images using the frozen classifier; and (3) GRPO~\cite{grpo}, which uses these scores to optimize the naming policy. Auxiliary rewards encourage concise, distinct, non-copying, and well-formatted prompts. The classifier and generator remain frozen throughout training. For the method overview see Fig.~\ref{fig:overview}.

\subsection{Problem Formulation}
\label{sec:problem}

\paragraph{Classifier and channels}
Let $f$ be a frozen image classifier and $F(x)\in\mathbb{R}^{C\times h\times w}$ the feature map of its last feature-extraction stage, taken before global average pooling. With $\bar F_c(x)=\frac{1}{hw}\sum_p F_c(x)_p$, the logit of class $y$ is $\sum_c w_{y,c}\bar F_c(x)+b_y$, so every channel contributes additively and independently to the decision. Channels are a natural unit to explain because each is a learned pattern detector whose contribution to a logit is read off the classifier weights exactly.

\paragraph{Which channels to explain}
For an image $x$ with prediction $\hat y$, we score each channel by its contribution to the predicted logit, $s_c(x)=w_{\hat y,c}\,\bar F_c(x)$, and explain
\begin{equation}
  \mathcal{C}(x)=\operatorname{TopK}_c\, s_c(x)=\{c_1,\dots,c_K\},\quad K=4 .
\end{equation}
The selection is made per image, so the explanation covers the features that supported this prediction. The $K$ channels are explained jointly. They often fire in the same region, and seeing all of them lets the policy assign different concepts to them, while the reward can penalize prompts that drive their siblings.

\paragraph{Purity and leakage}
Let $z$ be an image. For channel $c$ we locate its strongest response, $p^\ast=\arg\max_p F_c(z)_p$, and define the purity, following~\cite{epic},
\begin{equation}
  \mathrm{purity}_c(z)=\frac{F_c(z)_{p^\ast}}{\lVert F(z)_{p^\ast}\rVert_2}.
  \label{eq:purity}
\end{equation}
It measures how much of the activation vector at the location where $c$ fires is explained by $c$ alone. Purity treats all $C$ channels similarly, but the explanation must separate the $K$ selected ones, so we add a leakage term over the other selected channels $s\in\mathcal{C}(x)\setminus\{c\}$:
\begin{equation}
  \mathrm{leak}_c(z)=\max_{s\neq c}\Bigl[\tfrac{F_s(z)_{p^\ast}}{\lVert F(z)_{p^\ast}\rVert_2}\Bigr]_+ ,
  \label{eq:leak}
\end{equation}
with $[\cdot]_+=\max(0,\cdot)$. We use the maximum rather than the mean because a single strong competitor is what makes a prototype ambiguous, and a mean would hide it behind several weak channels. Leakage is defined only with respect to the $K$ selected channels, not all $C$.

\paragraph{Objective} Let $\mathcal{T}$ denote the frozen text-to-image generator and $\epsilon$ its sampling noise. Given the evidence $E(x)$ extracted from an input image, our goal is to learn a policy $\pi_\theta$ that generates a set of prompts $a=(a_1,\ldots,a_K)$, one for each selected channel. Each prompt is evaluated by rendering an image with $\mathcal{T}$ and measuring whether the resulting image selectively activates its corresponding target channel. We therefore optimize the expected channel selectivity across input images, generated prompts, and generator noise:

\begin{equation}
  \max_\theta\ \mathbb{E}_{x}\,\mathbb{E}_{a\sim\pi_\theta(\cdot\mid E(x))}\,\mathbb{E}_{\epsilon}\Bigl[\tfrac1K\textstyle\sum_{k}Q\bigl(c_k,\mathcal{T}(a_k,\epsilon)\bigr)\Bigr],
\end{equation}
where $Q(c,z)=\mathrm{purity}_c(z)-\lambda\,\mathrm{leak}_c(z)$ measures how strongly image $z$ activates channel $c$ relative to competing channels. The purity and leakage terms are defined in Eqs.~\ref{eq:purity} and~\ref{eq:leak}. Since prompts are discrete token sequences and the reward is obtained only after image generation and classifier evaluation, we optimize $\pi_\theta$ using policy gradients rather than differentiating through $\mathcal{T}$ or the classifier $f$. Importantly, this objective measures the \emph{selectivity of generated images}; it does not, on its own, establish that a prompt causally explains the activation of its target channel in the original image $x$.

\subsection{Channel Evidence}
\label{sec:evidence}

An activation map says where a channel fires, not what it means, and a language model cannot read raw activations. We therefore turn each channel into text that the policy can reason over. For channel $c_k$ we take the peak $p_k^\ast=\arg\max_p F_{c_k}(x)_p$ and record (i)~its coarse position $\ell_k$ on a $3\times3$ grid (e.g.\ ``upper-left''), and (ii)~a BLIP-2~\cite{blip2} caption $d_k$ of a crop centered at $p_k^\ast$ spanning $45\%$ of the image side. The crop trades off two failure modes: a larger window mixes unrelated content, a smaller one loses the context needed to recognize a part. A global caption $d_0$ of the full image supplies scene context. The policy input is
\begin{equation}
  e_k=(\ell_k,d_k),\qquad E(x)=(d_0,e_1,\dots,e_K).
\end{equation}
BLIP-2 provides an approximate description of nearby content; it does not know which aspect of that content the channel encodes (a ``dog's ear'' crop may excite a fur-texture channel). The concept is therefore a hypothesis from the policy, validated by the reward in Sec.~\ref{sec:reward}.

\subsection{Concept Naming Policy}
\label{sec:policy}

The policy $\pi_\theta(a\mid E(x))$ is Qwen2.5-7B-Instruct~\cite{qwen25} with LoRA adapters (rank $64$, $\alpha=128$). The base weights, the classifier, BLIP-2 and the generator are frozen, so only the low-rank parameters are trained. The policy never renders images and never sees activations. It only learns which wordings earn a high reward once they are rendered and scored.

The input is a fixed instruction, the global caption $d_0$ and the evidence $e_1,\dots,e_K$. All $K$ channels are named in one pass, so the model can give different concepts to channels that share an image region. Each prompt must (a)~describe one visual property , (b)~have $4$--$12$ words, and (c)~carry a type tag. The type list and the length cap keep prompts on one specific visual property. Without them the classifier would reward whole-object names too easily. The completion consists of a short rationale in \texttt{<think>} tags and one line per channel in \texttt{<answer>} tags, e.g.\ \texttt{A: texture: wrinkled pale-green leaf surface, macro}. The tag is removed before rendering. A completion that does not parse gets zero reward for the missing channels. We provide details including full policy instruction in the Supplementary Material.

\begin{figure*}[!t]
  \centering
  \begin{subfigure}[t]{0.56\textwidth}
    \centering
    \includegraphics[width=\linewidth]{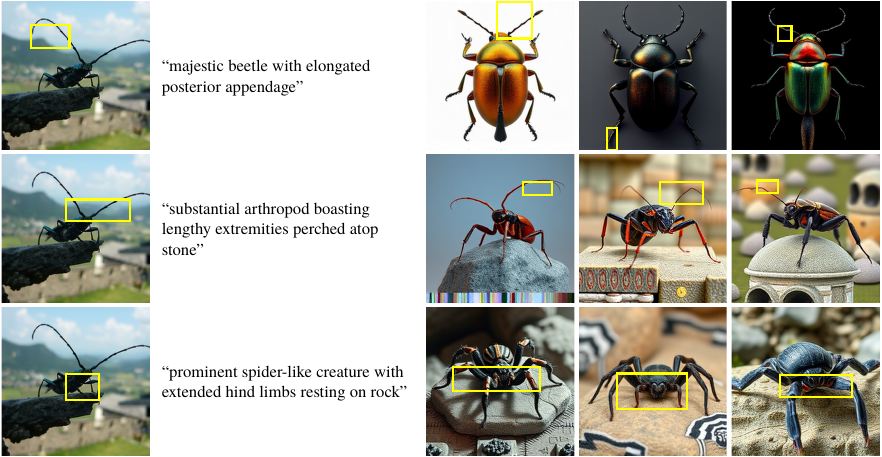}
    \caption{\our{}}
  \end{subfigure}\hfill
  \begin{subfigure}[t]{0.39\textwidth}
    \centering
    \includegraphics[width=\linewidth]{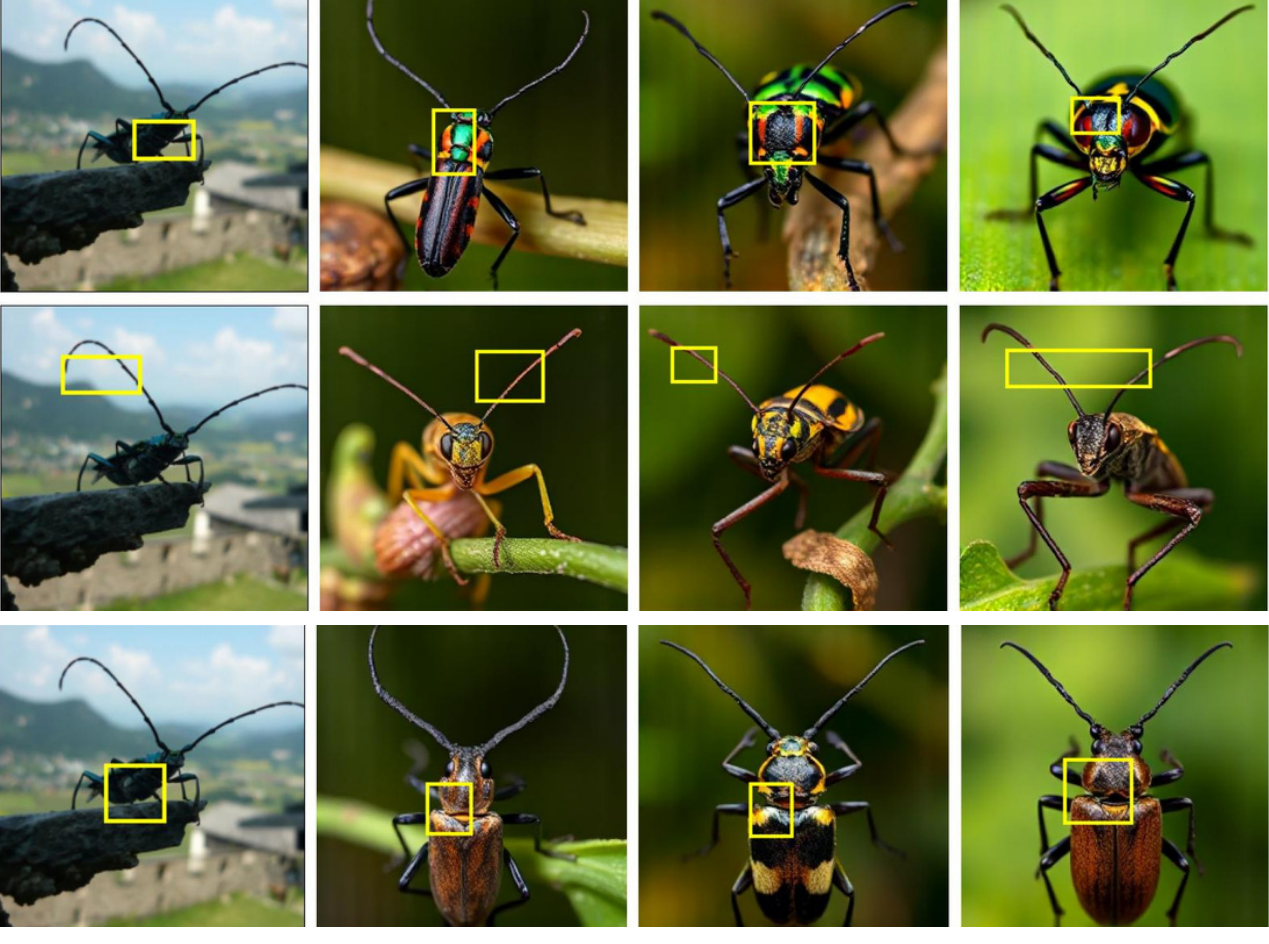}
    \caption{ProDG}
  \end{subfigure}
  \caption{\textbf{\our{} pairs each generated prototype with a text prompt that names the feature the channel represents.} Its meaning is readable at a glance. ProDG shows only visual prototypes with no semantic labels, and end-users have to infer what each one means. We show explanations for the top-3 channels of ResNet-34 for the same ImageNet validation image.}
  \label{fig:qual_imagenet}
  \vspace{-0.4cm}
\end{figure*}

\subsection{Generative Purity Reward}
\label{sec:reward}

A fluent prompt may have nothing to do with what drives a channel, and a text-to-image generator need not agree with the classifier. The classifier $f$ is the only available judge of whether a prompt produces images that activate the target channel, so we score the images the prompt generates. The reward loop is prompt $\to$ image $\to$ classifier $\to$ reward.

\paragraph{Rendering}
Each prompt $a_k$ is rendered into $M$ images,
\begin{equation}
  z_{k,m}=\mathcal{T}(a_k,\epsilon_{k,m}),\qquad m=1,\dots,M,
\end{equation}
with FLUX.1-schnell~\cite{flux} (4 steps, $256\times256$, no guidance). One image can score high or low by chance alone, so using $M$ samples per prompt makes the reward less dependent on a single draw. During training we use $M=2$. The noise $\epsilon_{k,m}$ is shared across the $G$ completions for the same input, so that reward differences within a group reflect the prompts rather than the sampled noise.

\paragraph{Score}
Each $z_{k,m}$ is passed through $f$ and scored with purity and leakage measures, with $c=c_k$:
\begin{equation}
  R_{\mathrm{pur}}(a)=\frac{1}{KM}\sum_{k=1}^{K}\sum_{m=1}^{M}\bigl[\mathrm{purity}_{c_k}(z_{k,m})-\lambda\,\mathrm{leak}_{c_k}(z_{k,m})\bigr],
  \label{eq:purity_reward}
\end{equation}
with $\lambda=0.5$. The first term rewards a prompt when the target channel dominates at its own peak. The second term penalizes the visual properties that also drive the other selected channels, so the four prompts end up being channel-specific. The weight $\lambda$ sets the trade-off. At $\lambda=0$ prompts may share visual properties across channels. A large $\lambda$ also penalizes channels that are legitimately correlated.

\subsection{Auxiliary Rewards}
Purity and leakage evaluate the classifier's response, not the text of the prompts. On their own, they do not ensure that the prompts are distinct, concise, not copied from the input, or correctly formatted. We therefore add four auxiliary terms computed from the text. Each term is averaged over the $K$ prompts.

\noindent\textbf{Distinctness.} Prompts for different channels should describe different visual properties. Let $\bar J$ be the mean pairwise Jaccard similarity of the content-word sets and $n_{\mathrm t}$ the number of distinct type tags:
\begin{equation}
  R_{\mathrm{dist}}=0.7\,(1-\bar J)+0.3\,\tfrac{n_{\mathrm t}-1}{K-1}.
\end{equation}
Word overlap only approximates semantics. The leakage term (Eq.~\ref{eq:purity_reward}) provides a classifier-based counterpart.

\noindent\textbf{Length.} We encourage concise prompts by assigning $R_{\mathrm{len}}=1$ to prompts of $4$--$12$ words, with the reward linearly decreasing to $0$ at $30$ words. This discourages overly long descriptions while allowing modest deviations from the preferred range.

\noindent\textbf{Copying.} A prompt that repeats the input captions instead of describing a visual property gets $R_{\mathrm{copy}}=0$ if it contains a four-word span of $d_0$, a five-word span of a crop caption, or instruction text. Otherwise
\begin{equation}
  R_{\mathrm{copy}}=1-\mathrm{clip}\Bigl(\tfrac{\rho-\tau}{1-\tau},0,1\Bigr),\quad \tau=0.4,
\end{equation}
where $\rho$ is the fraction of caption content words reused. The threshold $\tau$ allows ordinary vocabulary overlap and penalizes only heavy reuse.

\noindent\textbf{Format.} We assign $R_{\mathrm{fmt}}=1$ if the completion contains exactly one \texttt{<think>} block followed by one \texttt{<answer>} block, with a valid entry for each channel, and $0$ otherwise. This constraint ensures that the generated output can be reliably parsed and evaluated. The overall reward is
\begin{equation}
  R=R_{\mathrm{pur}}+0.3\,R_{\mathrm{dist}}+0.1\,(R_{\mathrm{len}}+R_{\mathrm{copy}}+R_{\mathrm{fmt}}).
  \label{eq:total_reward}
\end{equation}
Purity carries the largest weight, and the other terms act as soft constraints.

\subsection{Optimization with GRPO}
\label{sec:training}
The policy emits discrete tokens. They pass through the image generator and a classifier before they become a scalar score, so the reward cannot be backpropagated to the policy. Supervised learning is not an option either. It would need a reference prompt for every channel, and none exists. Many different prompts produce prototypes of the same visual property, and a prompt is judged by the images it renders. We treat the reward as a constant and train the policy with reinforcement learning.

\paragraph{Group-relative policy optimization}
GRPO~\cite{grpo} compares sampled answers to the same input and does not learn a value network. For each input $x$ we sample a group of $G=8$ completions from the current policy, $a_i\sim~\pi_{\theta_{\mathrm{old}}}(\cdot\mid E(x))$, where a completion is the full policy output including the rationale. Each completion gets one scalar reward $R_i=R(a_i)$ (Eq.~\ref{eq:total_reward}), normalized within the group:
\begin{equation}
  \hat A_i=\frac{R_i-\operatorname{mean}(R_{1:G})}{\operatorname{std}(R_{1:G})+\delta},
\end{equation}
with a small constant $\delta$. Completions above the group mean get a positive advantage and those below it a negative one. Rewards differ in level between images and cannot be compared across them, which is why we normalize within each group. Every token of $a_i$ receives the same advantage $\hat A_i$. For token $t$ of completion $a_i$, let
\begin{equation}
  r_{i,t}(\theta)=\frac{\pi_\theta(a_{i,t}\mid E(x),a_{i,<t})}{\pi_{\theta_{\mathrm{old}}}(a_{i,t}\mid E(x),a_{i,<t})}
\end{equation}
be the probability ratio between the current and the sampling policy, and
\begin{equation}
  \ell_{i,t}=\min\bigl(r_{i,t}\hat A_i,\ \mathrm{clip}(r_{i,t},1\!-\!\epsilon,1\!+\!\epsilon)\hat A_i\bigr)-\beta\,\mathbb{D}_{i,t}
\end{equation}
the clipped per-token term, where $\mathbb{D}_{i,t}$ is the KL penalty toward the reference policy $\pi_{\mathrm{ref}}$ at that token. We maximize its average over the group:
\begin{equation}
  \mathcal{J}(\theta)=\mathbb{E}_{x,\,\{a_i\}\sim\pi_{\theta_{\mathrm{old}}}}\Bigl[\tfrac1G\sum_{i=1}^{G}\tfrac1{|a_i|}\sum_{t=1}^{|a_i|}\ell_{i,t}\Bigr].
  \label{eq:grpo}
\end{equation}
The KL term's weight $\beta$ keeps the policy close to $\pi_{\mathrm{ref}}$ and limits how far it can drift toward text that only exploits the reward. Losses are averaged over the tokens of each completion and then over the group. Only the LoRA parameters receive gradients. For the complete training procedure see Alg.~\ref{alg:train}.

\begin{algorithm}[t]
\caption{Training the prompt policy $\pi_\theta$.}
\label{alg:train}
\begin{algorithmic}[1]
\small
\Require Training images $\mathcal{X}$, frozen classifier $f$, frozen generator $\mathcal{T}$, policy $\pi_\theta$ (LoRA)
\Ensure Trained LoRA weights of $\pi_\theta$
\For{each image $x\in\mathcal{X}$}
  \State Select top-$K$ channels $\mathcal{C}(x)$ by $w_{\hat y,c}\bar F_c(x)$
  \State Build evidence $E(x)=(d_0,e_1,\dots,e_K)$ \Comment{peaks, locations, BLIP-2 captions}
  \State Sample $G$ completions $\{a_i\}\sim\pi_{\theta_{\mathrm{old}}}(\cdot\mid E(x))$
  \For{$i=1,\dots,G$}
    \State Render $z_{k,m}=\mathcal{T}(a_{i,k},\epsilon_{k,m})$ for all $k,m$ \Comment{shared noise $\epsilon_{k,m}$}
    \State Score with $f$: $R_{\mathrm{pur}}$ (Eq.~\ref{eq:purity_reward})
    \State Compute $R_{\mathrm{dist}},R_{\mathrm{len}},R_{\mathrm{copy}},R_{\mathrm{fmt}}$ from the text
    \State $R_i \gets R$ (Eq.~\ref{eq:total_reward})
  \EndFor
  \State $\hat A_i\gets\dfrac{R_i-\mathrm{mean}(R_{1:G})}{\mathrm{std}(R_{1:G})+\delta}$ for $i=1,\dots,G$
  \State Update $\theta$ by gradient ascent on $\mathcal{J}(\theta)$ (Eq.~\ref{eq:grpo})
\EndFor
\end{algorithmic}
\end{algorithm}

\paragraph{Why the components work together}
The evidence ties each prompt to a location in $x$. The type tag, the length limit and the distinctness reward push each prompt toward one visual property that differs from its siblings. The purity reward then checks the prompt on rendered images with $f$ and penalizes overlap between channels, and GRPO turns these comparisons into a policy that writes prompts with high reward. Each step covers a weakness of the one before it. Captions can be wrong, so the reward does not trust them. A prompt can be generic, so the type tag and the length limit constrain it. The generator can ignore part of a prompt, so we score the images it produces and not the text. The policy can also learn to exploit the reward, which the auxiliary terms and the KL penalty limit. At inference, the policy needs no reward model and no training data. It reads the evidence and writes the prompts, then FLUX renders them as prototypes.

\section{Experiments and Results}

This section evaluates whether \our{} explains the channels of a trained classifier with short, single-concept prompts, pure prototypes and heatmaps that point at the evidence the classifier actually uses. We proceed in four steps. First, we describe the experimental setup. Second, we measure the faithfulness of the heatmaps and bounding boxes that localise each explained channel in the input image with Deletion and Insertion AUC. Third, we compare \our{} qualitatively against ProDG~\cite{prodg}. Fourth, a user study measures how well people understand and rate \our{} explanations. We close with failure cases that we observed and that bound the claims we make.

\subsection{Experimental Setup}

\paragraph{Classifiers} Our main experiments use ImageNet-1k classifiers with the torchvision
pre-trained weights: ResNet-18/34/50, ConvNeXt-T and DenseNet-121. For the fine-grained datasets CUB-200-2011, Stanford Dogs and Stanford Cars we use classifiers that we trained ourselves on the training split of each dataset (ResNet-34, ResNet-50, DenseNet-121, and ConvNeXt-T for CUB and Cars).  

\paragraph{Generators} The prompt generator is Qwen2.5-7B-Instruct with a LoRA adapter (rank $64$, $\alpha{=}128$), trained with GRPO (ms-swift). Image prototypes are produced by FLUX.1-schnell (4 steps, $256\times256$, 4 prototypes per prompt). The prompt generator is trained separately for every classifier.
\begin{table}[t]
\centering
\small
\caption{Deletion and Insertion AUC of the \our{} versus a random heatmap, on 2000 correctly
classified validation images per dataset. Lower is better for Deletion and higher is better for Insertion.}
\label{tab:faith_ins_del}
\resizebox{\linewidth}{!}{%
\begin{tabular}{l cccc cccc}
\toprule
& \multicolumn{4}{c}{ImageNet} & \multicolumn{4}{c}{CUB-200} \\
\cmidrule(lr){2-5}\cmidrule(lr){6-9}
& \multicolumn{2}{c}{Deletion $\downarrow$} & \multicolumn{2}{c}{Insertion $\uparrow$}
& \multicolumn{2}{c}{Deletion $\downarrow$} & \multicolumn{2}{c}{Insertion $\uparrow$} \\
\cmidrule(lr){2-3}\cmidrule(lr){4-5}\cmidrule(lr){6-7}\cmidrule(lr){8-9}
Model & \our{} & Rand. & \our{} & Rand. & \our{} & Rand. & \our{} & Rand. \\
\midrule
ResNet-18   & \textbf{0.187}  & 0.331 & \textbf{0.492} & 0.287 & -- & -- & -- & -- \\
ResNet-34    & \textbf{0.197} & 0.359 & \textbf{0.535} & 0.266 & \textbf{0.162} & 0.365 & \textbf{0.518} & 0.250 \\
ResNet-50    & \textbf{0.164} & 0.348 & \textbf{0.530} & 0.268 & \textbf{0.198} & 0.350 & \textbf{0.421} &  0.301\\
DenseNet-121 & \textbf{0.220} & 0.312 & \textbf{0.548} & 0.363 & \textbf{0.237} & 0.338 & \textbf{0.482}  & 0.288 \\
\bottomrule
\end{tabular}}
\vspace{-0.4cm}
\end{table}

\paragraph{Training} We train on $2700$ FLUX-generated class images for all datasets, captioned with BLIP-2. The top-4 channels of the classifier and their crop captions are computed for each image. Each training example is one image with its four channels. An optimization step uses $4$ images and $8$ sampled responses per image, which is $32$ completions in total with batch per-device $8$ and gradient accumulation $4$. We use
a constant learning rate of $5\cdot10^{-5}$ after $10$ warm-up steps, a KL weight of $\beta{=}0.005$ and sampling at temperature $1.0$ (top-$p$ $0.95$, top-$k$ $80$) with at most $384$ new
tokens. The experiments were conducted on a single NVIDIA GH200 96GB Superchip.

\subsection{Faithfulness}
To check whether the explanations reflect what the model uses, we measure the area under the deletion and insertion curves~\cite{rise}. Each channel heatmap is the product of the channel purity and its normalized activation magnitude, bilinearly upsampled to the input resolution. Both curves rank pixels by decreasing heatmap value and change them in $50$ steps, from $0\%$ to $100\%$ ($51$ points). After every step we record the softmax probability of the predicted class. Deletion starts from the original image and replaces the ranked pixels with zeros in the normalized input space. DAUC is the area under the resulting curve, and lower values mean that the heatmap points at pixels the model relies on. Insertion starts from a blurred copy of the input and restores the original pixels in the same order. IAUC is the area under this curve, and higher values mean that the highlighted pixels are enough to recover the model's prediction. As a reference we use a random heatmap: a $7{\times}7$ grid of i.i.d.\ uniform values, bilinearly upsampled to the input size. The grid matches the resolution of the feature map from which the \our{} heatmaps are computed. We evaluate on $2000$ correctly classified validation images per dataset. The results are presented in Tab.~\ref{tab:faith_ins_del}. On both datasets removing the highlighted pixels first lowers DAUC and restoring them raises the IAUC compared with baseline.

\subsection{Qualitative results}
Fig.~\ref{fig:qual_imagenet} compares explanations of the same ImageNet validation image from \our{} and ProDG for the top-3 channels of ResNet-34. Each \our{} row shows the input image, a one-concept prompt, and three prototypes generated from that prompt. ProDG visualizes a channel with prototypes taken from generated images and no textual description. The viewer has to infer the encoded concept from the images alone, which is often ambiguous when a prototype contains several objects or textures. \our{} names the concept in the prompt, and the prototypes illustrate it. The Supplementary Material presents further examples.
 
\begin{table}[!t]
\centering
\small
\caption{User study results ($N{=}30$, 6 explanations per question, 5-point scale; 180 ratings each). 95\% CIs are bootstrap intervals over participants. All means are significantly above the neutral midpoint 3 ($p<0.001$, sign-flip test).}
\label{tab:user_study}
\begin{tabular*}{\columnwidth}{@{\extracolsep{\fill}}lcc}
\toprule
Question & Mean [95\% CI] & \% $\geq$ 4 \\
\midrule
Q1 Similarity & 3.57 [3.29, 3.83] & 56 \\
Q2 Consistency & 3.95 [3.72, 4.18] & 73 \\
Q3 Visibility & 3.93 [3.68, 4.17] & 72 \\
Q4 Agreement & 4.31 [4.05, 4.54] & 81 \\
Q5 Specificity & 3.78 [3.39, 4.13] & 64 \\
Q6 Confidence & 3.93 [3.59, 4.23] & 68 \\
\bottomrule
\end{tabular*}
\end{table}

\begin{figure*}[!t]
  \centering
  \begin{subfigure}[t]{0.49\textwidth}
    \centering
    \includegraphics[width=\linewidth]{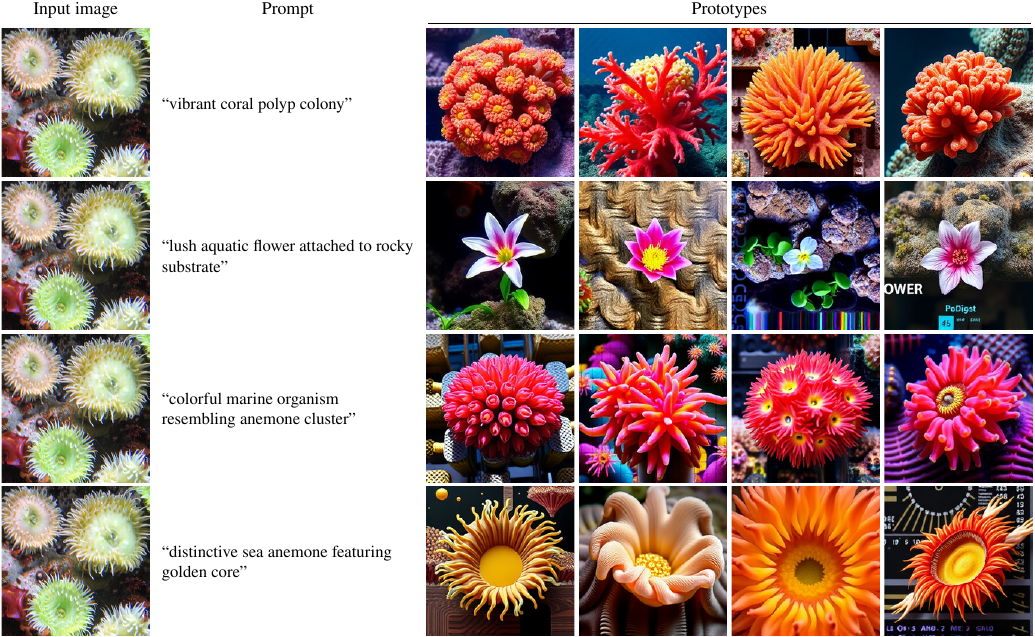}
    \caption{Text and glitches}
  \end{subfigure}\hfill
  \begin{subfigure}[t]{0.49\textwidth}
    \centering
    \includegraphics[width=\linewidth]{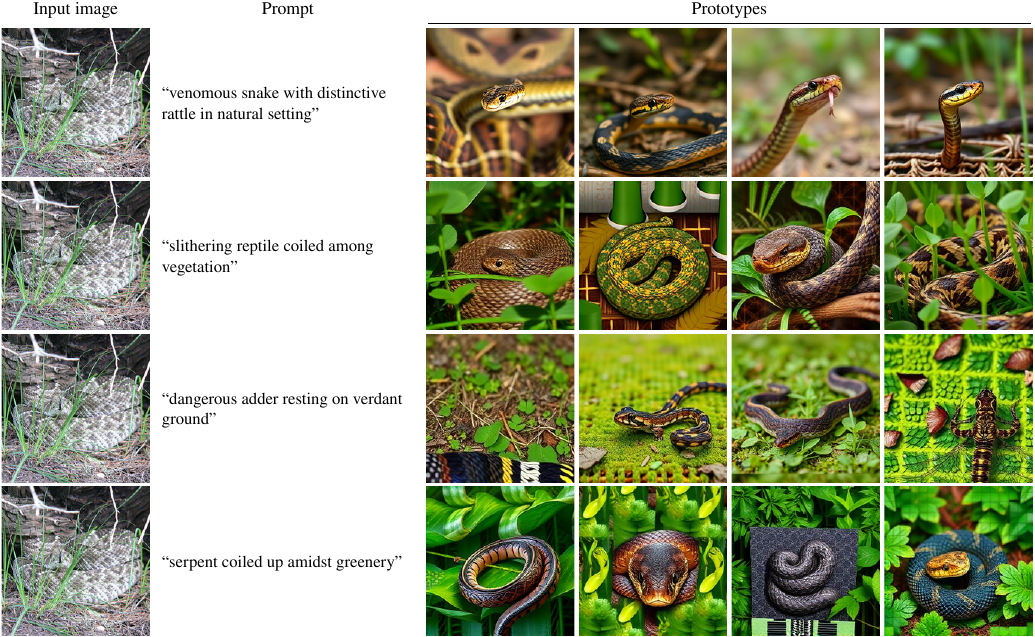}
    \caption{Unnatural compositions}
  \end{subfigure}
  \caption{\textbf{Visual artifacts and implausible compositions in generated prototypes.} (a)~FLUX sometimes adds text, digits, or noise patterns that the prompts do not contain. (b)~Some generated images show unnatural structures, such as flat panel-like surfaces, repetitive tiled backgrounds, and scenes that could not exist. A channel can be selective for a concept without the generated image looking coherent.}
  \label{fig:fail_flux}
  
\end{figure*}

\subsection{User Study}

We conducted a user study to assess whether the prototypes and text descriptions produced by \our{} are
perceived as faithful and understandable by people.
Participants were told that a model recognizing objects in images explains what it attends to with
prototypes, i.e.\ images illustrating a visual feature the model considers important.
They were also told that every explanation consists of two parts: a short text description of the feature and a set of
images generated from this description that show variations of the same feature. The questionnaire has two parts of three questions each, and every question is asked for each of
6 explanations. All answers are given on a five-point scale with verbal anchors.
Part~I concerns the prototypes and the input image:
\begin{enumerate}
  \item[(Q1)] \emph{similarity}: ``To what extent is the prototype similar to the input image?'' (from 1, completely
  dissimilar, to 5, very similar);
  \item[(Q2)] \emph{consistency}: ``To what extent do the images in this row show the same visual concept?''
  (from 1, completely inconsistent, to 5, very consistent);
  \item[(Q3)] \emph{visibility}: ``Does the prototype represent a feature that can actually be observed in the input
  image?'' (from 1, the feature is not present, to 5, clearly visible).
\end{enumerate}
\noindent Part~II concerns the text descriptions:
\begin{enumerate}
  \item[(Q4)] \emph{agreement}: ``How well do the images match the text description?'' (from 1, not at all, to 5, very
  well);
  \item[(Q5)] \emph{specificity}: ``How specific is the description in characterizing what is shown (e.g.\ color,
  material, arrangement, action or interaction)?'' (from 1, very generic, e.g.\ ``a dog'', to 5, very specific, e.g.\
  ``white dog with a long tail'');
  \item[(Q6)] \emph{confidence}: ``How confident are you that you understand which feature this explanation shows?''
  (from 1, not at all confident, to 5, very confident).
\end{enumerate}
Q1--Q3 assess whether the generated prototypes are faithful to the image and internally coherent, Q4 whether the text
actually describes the generated images, and Q5--Q6 whether the text is informative enough for a person to grasp the
feature.

The study was run as an online form with 30 participants of diverse academic backgrounds.
All participants rated the same explanations by \our{}, each for a different input image.
For each question we report the mean over all 180 ratings (30 participants $\times$ 6 explanations) with a 95\% percentile bootstrap confidence interval over participants (10{,}000 resamples), and the share of ratings of 4 or 5
(\cref{tab:user_study}). To test whether a question is rated above the neutral midpoint 3, we use a sign-flip test on per-participant means.

All six questions are rated significantly above the neutral midpoint ($p<0.001$). Agreement between the text and the
generated images (Q4) is rated highest (4.31; 81\% of ratings are 4 or 5), so the generated images follow the description.
Consistency (Q2) and visibility (Q3) are both close to 4 (3.95 and 3.93): the images in a row are perceived as one concept, and that concept is visible in the input image.
Participants were also confident about which feature an explanation shows (Q6, 3.93), and this holds across all six explanations (per-explanation means from 3.70 to 4.23).
Similarity to the input image (Q1) is rated lowest (3.57), which is expected since a prototype illustrates a single
concept rather than reproducing the whole image.

\subsection{Failure Cases}
\label{sec:failure}
Despite achieving high channel selectivity, generated prototypes can exhibit visual artifacts. We identify two recurring failure modes in the FLUX outputs (Fig.~\ref{fig:fail_flux}).

\paragraph{Text and rendering artifacts}
FLUX occasionally introduces spurious text, digits, watermarks, or color artifacts not specified by the prompts (Fig.~\ref{fig:fail_flux}a). For example, some generated prototypes contain illegible strings (e.g., ``OWER'' and ``PoDigst''), numerical markings, or bands of colored noise near image boundaries. These artifacts arise during image synthesis and are not stated by the naming policy.

\paragraph{Unnatural compositions}
Generated images may also exhibit implausible spatial arrangements or scene structures (Fig.~\ref{fig:fail_flux}b). Examples include subjects appearing on flat, panel-like surfaces, repetitive grid-like backgrounds, and animals placed in visually inconsistent environments. Although these images may preserve the intended visual concept, their composition can make the resulting prototypes less natural.

Importantly, these failure cases expose a limitation of FLUX. FLUX introduces artifacts that the prompts do not request, and our objective measures channel selectivity but not perceptual quality or plausibility, so a visually degraded prototype can still receive a high reward. Since these artifacts originate primarily from image synthesis, improving the text-to-image generator offers a complementary direction for improving prototype quality without modifying the proposed framework.

 \section{Conclusion}

We introduced \our{}, a framework that replaces continuous latent conditioning with interpretable text prompts for generative prototypes. Each prompt names a concept and directly conditions a frozen text-to-image generator, while classifier-based rewards encourage selective activation of the target channel. We optimize the naming policy with group-relative reinforcement learning, keeping the classifier and generator frozen. The resulting prototypes pair human-readable concept names with the images they generate, rather than adding captions after synthesis. In a user study, participants rated the alignment between prompts and generated images at 4.31/5 and the consistency of the images in a row at 3.95/5. These results show that discrete language policies can produce interpretable, classifier-verified prototypes without relying on opaque continuous latent representations.

\paragraph{Limitations}
\our{} inherits the limits of its components. The prototypes are rendered by a frozen text-to-image model, so they cannot show what that model cannot draw. Additionaly, the generator artifacts such as spurious text can appear in the images. 

\section*{LLM Usage Statement}
Claude (Anthropic) was used to assist with editing the manuscript, writing and debugging code and optimizing evaluation and analysis scripts. The idea and all mathematical formulations were developed by the authors. The authors reviewed and validated all code, experimental results, and the final manuscript, and take full responsibility for their accuracy and content.

{
    \small
    \bibliographystyle{ieeenat_fullname}
    \bibliography{main}

}

\clearpage
\appendix
\maketitlesupplementary

This supplement adds qualitative examples to the quantitative results of the main paper and reproduces the questionnaire of our user study. On ImageNet we
compare TePIC with EPIC and ProDG (Sec.~\ref{app:imagenet}). On fine-grained Stanford Dogs
(Sec.~\ref{app:dogs}) and CUB200-2011 (Sec.~\ref{app:birds}) we compare it with
ProDG only. The full questionnaire is in Sec.~\ref{app:userstudy}.

The qualitative figures share one layout. Each panel explains a single validation image, and each row in it is one of the three most active channels
of the method. A row shows the input image and three prototypes of that
channel, and for TePIC also the text prompt that generated them. Every method
selects its channels in its own feature space, so rows in different panels do
not correspond to the same channel. What we can compare is how well the
prototypes describe the concepts the network uses for the input.

\section{Qualitative Comparison on ImageNet}
\label{app:imagenet}

\begin{figure*}[t]
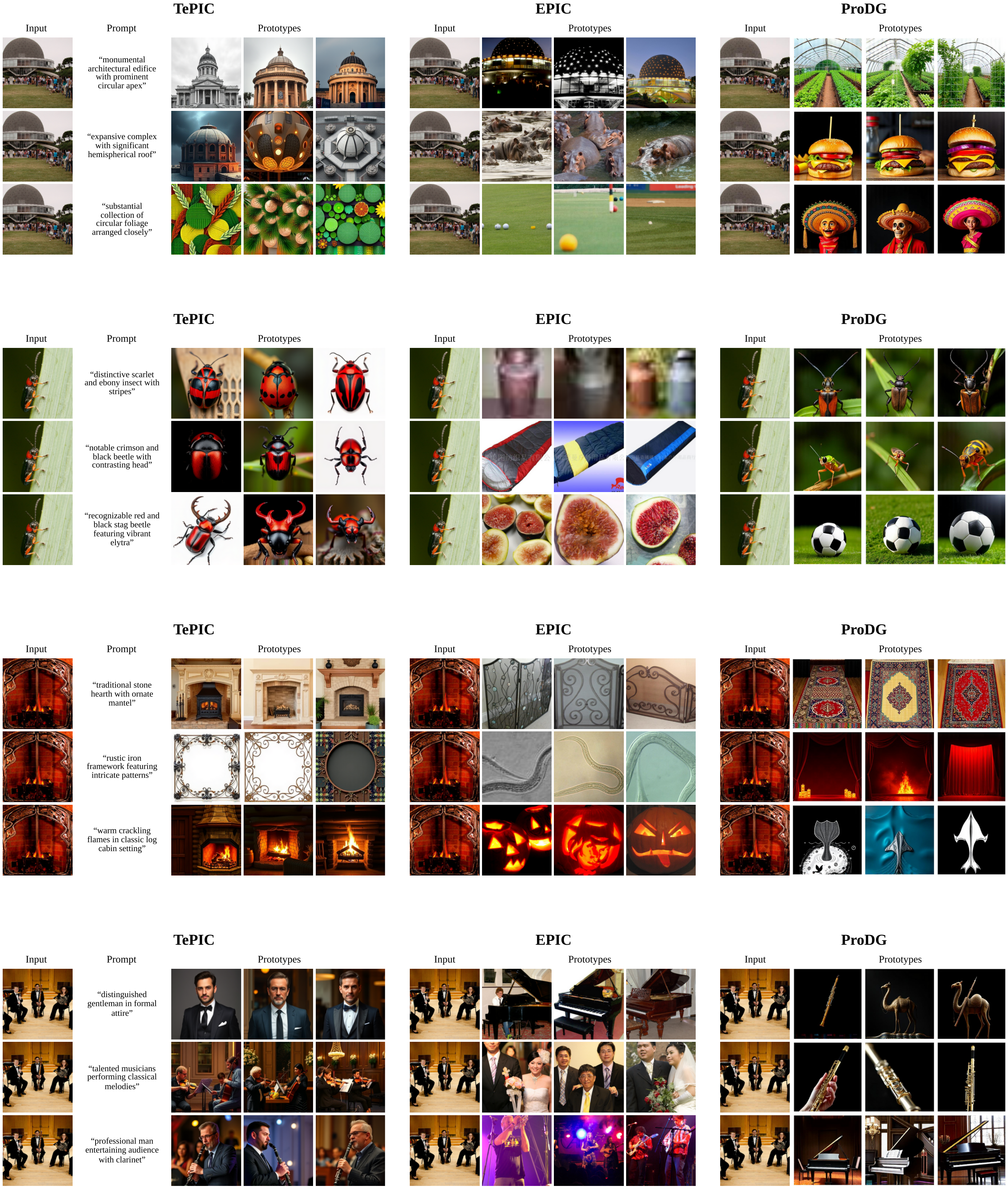

  \centering
  \QI{idx36361_tepic_epic_prodg_no_boxes.pdf}\\[25pt]
  \QI{idx15224_tepic_epic_prodg_no_boxes.pdf}\\[25pt]
  \QI{idx27804_tepic_epic_prodg_no_boxes.pdf}\\[25pt]
  \QI{idx27920_tepic_epic_prodg_no_boxes.pdf}
  \caption{TePIC (left), EPIC (middle) and ProDG (right) for four ImageNet
   validation images: a domed building, a beetle, a fireplace and a group of
   seated musicians (top to bottom).}
  \label{fig:app_qualitative_1}
\end{figure*}

Figure~\ref{fig:app_qualitative_1} shows four ImageNet validation images (a domed building, a beetle, a fireplace and a group of seated musicians)
explained by TePIC, EPIC and ProDG, all using a ResNet-34 trained on ImageNet.

TePIC prototypes stay close to the input, and the prompt says which concept they illustrate, so an end-user can verify it. For the domed building, two prompts
describe a monumental edifice with a circular apex or a hemispherical roof, and the prototypes are domed buildings. The third prompt (circular foliage arranged
closely) produces patterns of round leaves and fruit: that channel reacts to repeated round shapes, not to the building. For the beetle, the prompts
describe a scarlet or crimson and black insect, and the prototypes are red and
black beetles in different poses and on different backgrounds. For the
fireplace they are stone hearths with ornate mantels, wrought-iron frames and
burning logs. For the seated musicians they are men in formal attire, chamber
musicians with string instruments, and clarinet players.

The other two methods are less consistent. Some EPIC rows show clearly
different objects: hippos in water for the domed building, sleeping bags and
cut figs for the beetle, carved pumpkin lanterns for the fireplace, wedding
portraits for the musicians. This suggests that these channels respond to a
low-level property such as colour or texture and not to one semantic concept.
ProDG prototypes look clean, but they often show only one facet of a channel,
or something loosely related to it: greenhouse rows, burgers and figures in
sombreros (domed building), footballs (beetle), rugs and stage curtains
(fireplace), clarinets, camel figurines and grand pianos (musicians). Nothing
in the figure says what the prototypes in a row have in common and how it is related to the input image.

\section{Qualitative Results on Stanford Dogs}
\label{app:dogs}

\begin{figure*}[t]
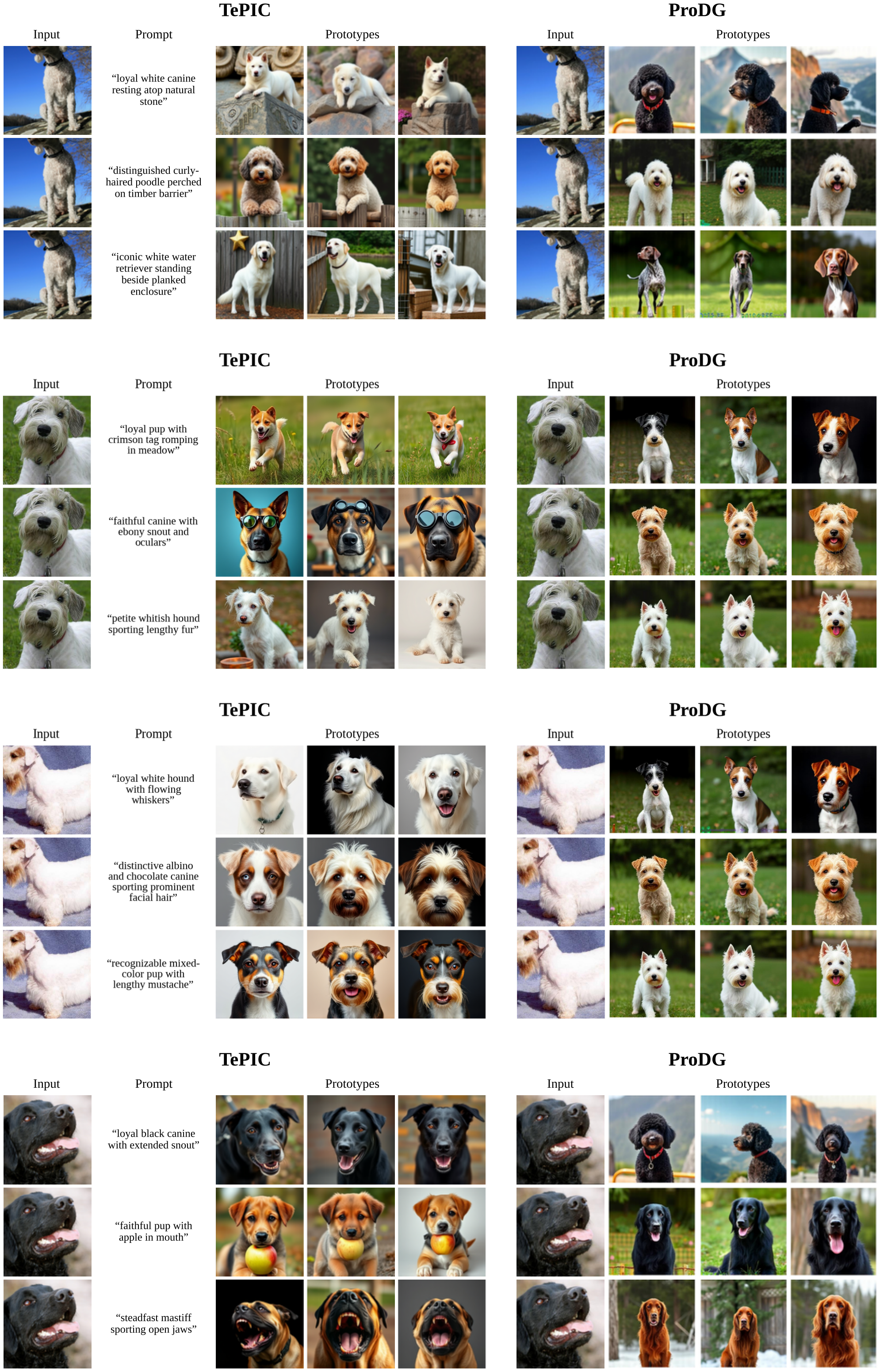

  \centering
  \QI{dog_n171_idx09052_bedlington_terrier_tepic_prodg.pdf}\\[10pt]
  \QI{dog_n178_idx09514_sealyham_terrier_tepic_prodg.png}\\[10pt]
  \QI{dog_n179_idx09527_sealyham_terrier_tepic_prodg.png}\\[10pt]
  \QI{dog_n196_idx10324_curly_coated_retriever_tepic_prodg.pdf}
  \caption{TePIC (left) and ProDG (right) for a Bedlington terrier, two
   different Sealyham terrier images and a curly-coated retriever (top to
   bottom). The TePIC prompts change with the input, while the ProDG
   prototypes depend only on the channel.}
  \label{fig:dogs_1}
\end{figure*}

\begin{figure*}[t]
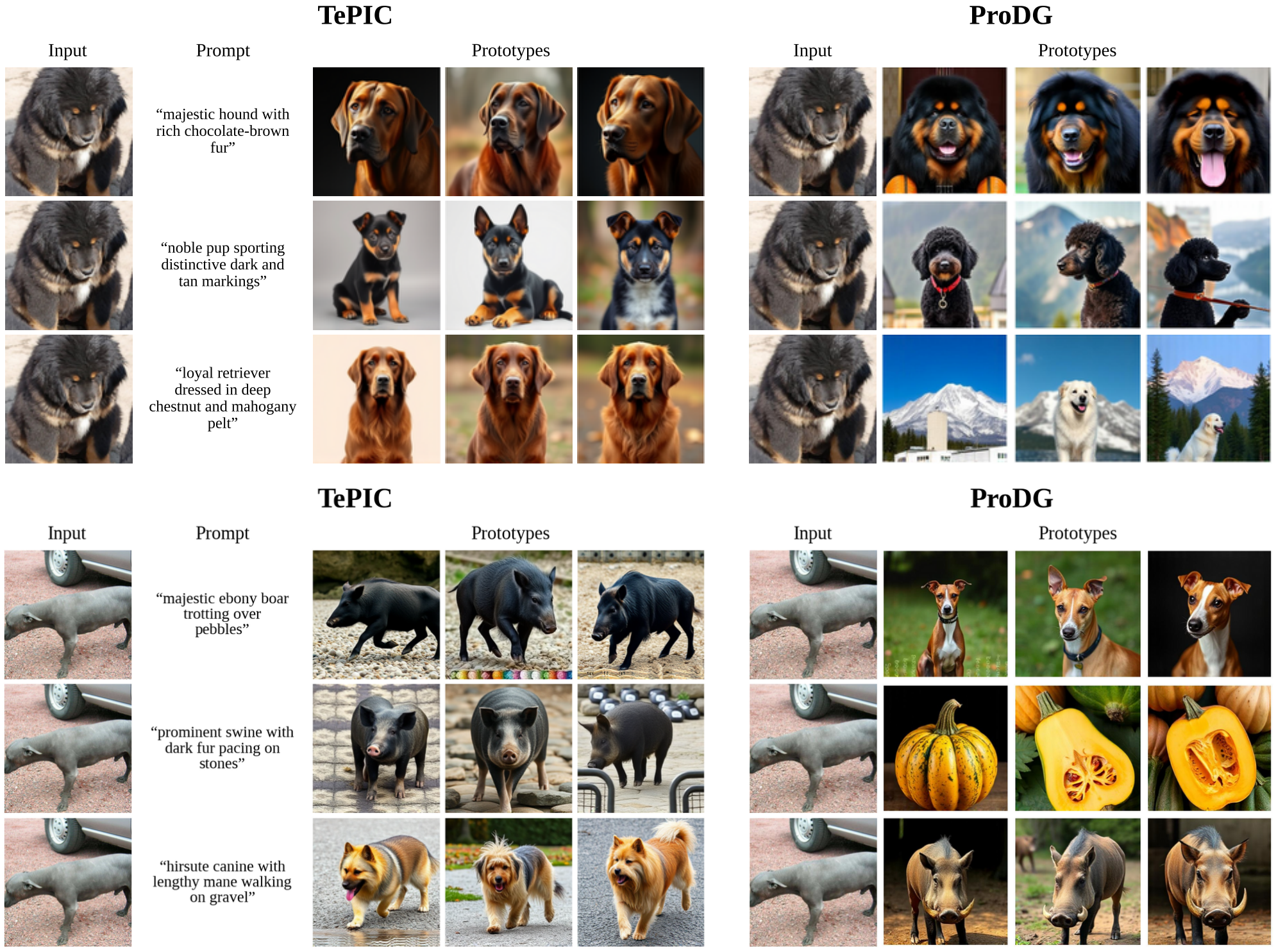

  \centering
  \QI{dog_n222_idx12200_tibetan_mastiff_tepic_prodg.pdf}\\[3pt]
  \QI{dog_n243_idx13403_mexican_hairless_tepic_prodg.png}
  \caption{TePIC (left) and ProDG (right) for a Tibetan mastiff (top) and a
   Mexican hairless dog (bottom).}
  \label{fig:dogs_2}
\end{figure*}

Figures~\ref{fig:dogs_1} and~\ref{fig:dogs_2} compare TePIC and ProDG on Stanford Dogs validation images: a Bedlington terrier, two Sealyham terriers,
a curly-coated retriever, a Tibetan mastiff and a Mexican hairless dog.

The TePIC prompts describe what is visible in the input: coat type and colour,
accessories, objects held in the mouth, or the surrounding scene. The
prototypes follow the prompts. Some examples are a white dog resting on natural
stone, a pup with a crimson tag romping in a meadow, a dog wearing goggles and
a pup with an apple in its mouth. 

ProDG prototypes are clean and mostly show dogs with similar coats or from
related breeds. Several rows are only loosely related to the input, though. One
example is black poodles in front of mountains, which appear for the Bedlington
terrier, the retriever and the mastiff. No text says what the images in a row
have in common. The Mexican hairless dog (Fig.~\ref{fig:dogs_2}) shows a
different effect: in both methods some channels respond to smooth grey skin
and not to dogs at all. TePIC shows black boars and swine, ProDG shows squashes
and boars. Only the TePIC prompt states the concept explicitly.

\section{Qualitative Results on CUB200-2011}
\label{app:birds}

\begin{figure*}[t]
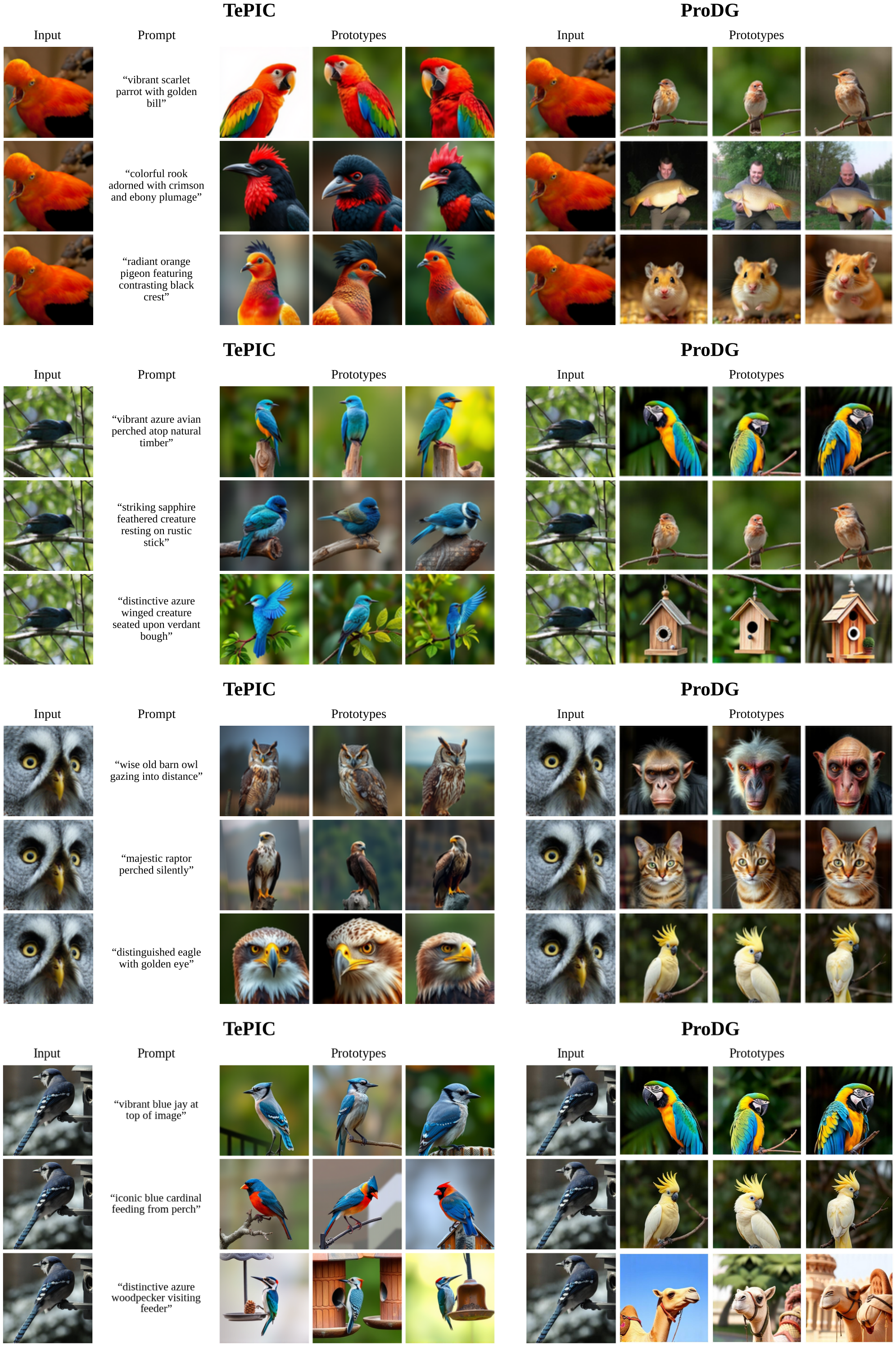

  \centering
  \QI{bird_n007_idx00396_cock_tepic_prodg.pdf}\\[3pt]
  \QI{bird_n013_idx00719_indigo_bunting_tepic_prodg.pdf}\\[3pt]
  \QI{bird_n022_idx01211_great_grey_owl_tepic_prodg.pdf}\\[3pt]
  \QI{bird_n018_idx00889_jay_tepic_prodg.png}
  \caption{TePIC (left) and ProDG (right) for an orange bird, an indigo
   bunting, a great grey owl and a jay (top to bottom).}
  \label{fig:birds_1}
\end{figure*}

Figure~\ref{fig:birds_1} compares TePIC and ProDG on four images from the CUB200-2011 validation subset.

The TePIC prompts describe the input well. For the great
grey owl, the prompts name a barn owl, a raptor and an eagle, and the prototypes are owls and birds of prey. For the jay, the prompts name a blue
jay, a cardinal and a woodpecker at a feeder, and the prototypes are blue jays,
songbirds with blue and red plumage and bird feeders. The prompts are not always exact, since the owl is called a barn owl, an eagle and a generic
raptor. Within a channel, the three prototypes agree
with each other and with the prompt, which makes the concept easy to read from the picture. The ProDG prototypes are also coherent within a channel, but they are not
always close to the class. Some channels agree with the input, such as small
songbirds on a branch for the orange bird and the bunting. Others pick up a
visual cue that the class shares with other categories: a man holding a large
fish and hamsters (orange bird), a birdhouse (bunting), monkeys and cats (owl),
and yellow-crested cockatoos (owl and jay). The jay also activates channels for
blue macaws and for camel figurines. ProDG shows what a channel has learned
and does not describe the input, so its explanation is less tied to the image,
and the reader has to infer the connection from the prototypes alone. The
TePIC prompt states the concept directly, which makes the explanation easier to
judge.

\section{User Study Questionnaire}
\label{app:userstudy}

This section reproduces the questionnaire as participants saw it in an online
form. Each of the six questions was asked for six different explanations, which
gives 36 items. Examples, wording, response scales and images are unchanged. Every item
had a five-point scale with verbal anchors, only one answer could be selected,
and no question could be skipped. Part~I (Q1--Q3) asks how the prototypes
relate to the input image, and Part~II (Q4--Q6) asks about the text
descriptions. Each figure shows the six examples of one question.

\subsection{Introduction shown to participants}
\textbf{Evaluation of Text-Guided Visual Explanations of AI Models --- User Study}\\[3pt]
The aim of this study is to understand how people interpret explanations generated by an artificial intelligence
model that recognizes objects in images.

The model explains what it ``pays attention to'' using prototypes: images that illustrate a visual feature the model
considers important. In this study, each explanation consists of two parts:
\begin{itemize}
  \item a short text description of the feature, and
  \item a set of images generated from this description, showing variations of the same feature.
\end{itemize}
Participation does not require technical knowledge or experience in computer science. We are interested in your
intuitive, visual assessment. There are no right or wrong answers. Please base your judgments on your own visual
impression.

\subsection{Worked example}

Below we present an example explanation. The model analyzes an image of a crayfish. Each row of images shows several
variations of one feature, generated from the text description shown in the second column. All images in a row are
meant to show the same feature.

\begin{figure*}[t]
  \centering
  \includegraphics[width=0.9\textwidth]{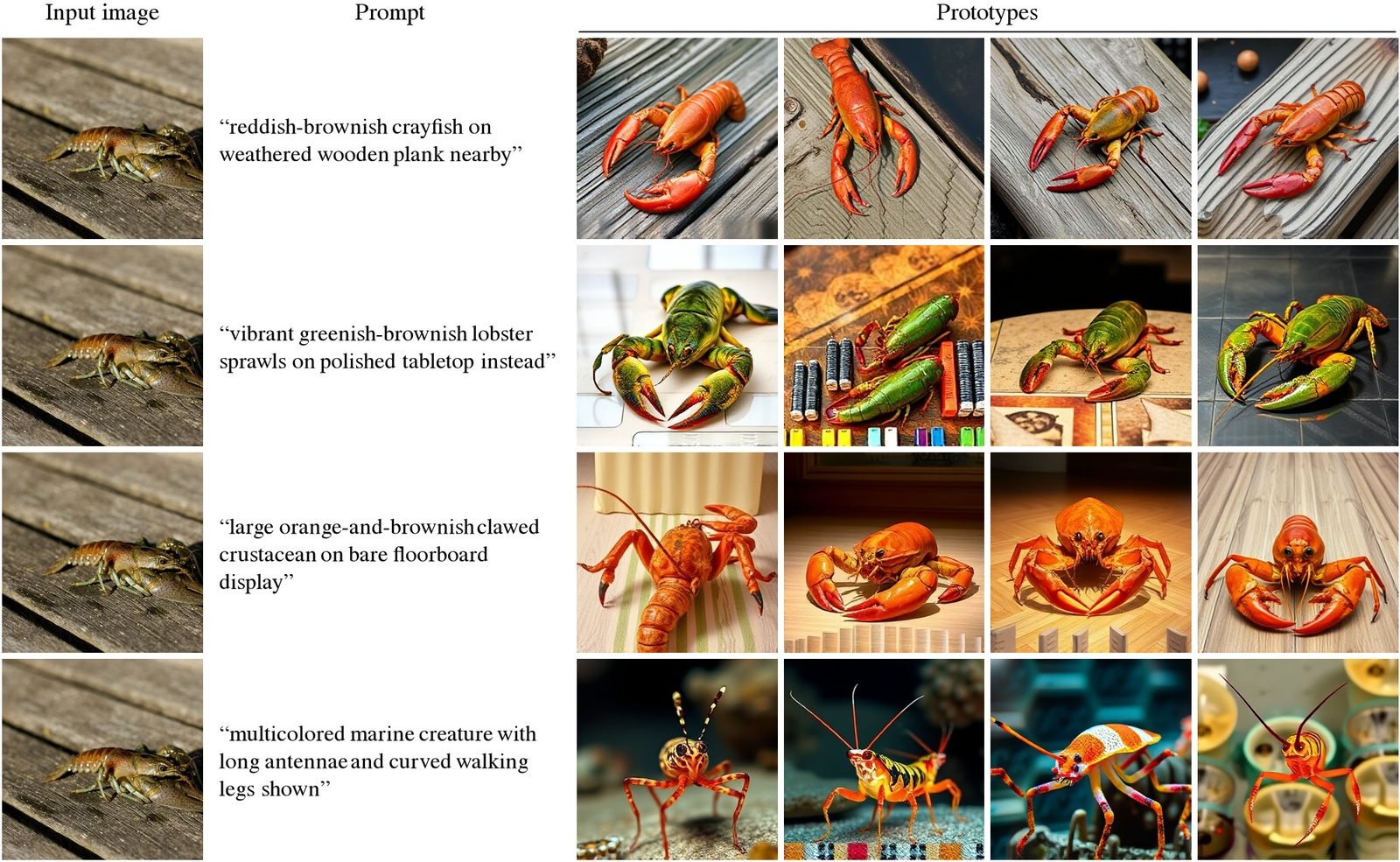}
  \caption{Worked example shown before the questions (predicted class: crayfish).}
  \label{fig:us_example}
\end{figure*}

\StudyFig{%
  \begin{minipage}{0.9\textwidth}\small
  \textbf{\large Part I --- Visual consistency of prototypes with the image}\\[4pt]
  \textbf{Q1 (similarity).} \textbf{To what extent is the prototype similar to the input image?}
  \\ Evaluate the similarity of features such as colour, shape, texture and object fragments. Do not assess the overall meaning of the image --- focus only on individual visual features.
  \\ \emph{Response scale (1--5):} 1 --- completely dissimilar; 2 --- rather dissimilar; 3 --- partially similar; 4 --- similar; 5 --- very similar.
  \end{minipage}\\[8pt]}
  {q1}{Q1 (similarity)}
  {03}{04}{05}{06}{07}{08}

\StudyFig{%
  \begin{minipage}{0.9\textwidth}\small
  \textbf{Q2 (consistency).} \textbf{To what extent do the images in this row show the same visual concept?}
  \\ In other words, do the images look like different variations of one feature?
  \\ \emph{Response scale (1--5):} 1 --- completely inconsistent; 2 --- rather inconsistent; 3 --- partially consistent; 4 --- consistent; 5 --- very consistent.
  \end{minipage}\\[8pt]}
  {q2}{Q2 (consistency)}
  {09}{10}{11}{12}{13}{14}

\StudyFig{%
  \begin{minipage}{0.9\textwidth}\small
  \textbf{Q3 (visibility).} \textbf{Does the prototype represent a feature that can actually be observed in the input image?}
  \\ \emph{Response scale (1--5):} 1 --- the feature is not present in the image; 2 --- rather not visible; 3 --- hard to tell; 4 --- rather visible; 5 --- clearly visible.
  \end{minipage}\\[8pt]}
  {q3}{Q3 (visibility)}
  {15}{16}{17}{18}{19}{20}

\StudyFig{%
  \begin{minipage}{0.9\textwidth}\small
  \textbf{\large Part II --- Text descriptions}\\[4pt]
  \textbf{Q4 (agreement).} \textbf{How well do the images match the text description?}
  \\ \emph{Response scale (1--5):} 1 --- not at all; 2 --- poorly; 3 --- partially; 4 --- well; 5 --- very well.
  \end{minipage}\\[8pt]}
  {q4}{Q4 (agreement)}
  {21}{22}{23}{24}{25}{26}

\StudyFig{%
  \begin{minipage}{0.9\textwidth}\small
  \textbf{Q5 (specificity).} \textbf{How specific is the description in characterizing what is shown (e.g.\ colour, material, arrangement, action or interaction)?}
  \\ \emph{Response scale (1--5):} 1 --- very generic (only names an object, e.g.\ ``a dog''); 2 --- rather generic; 3 --- moderately specific; 4 --- specific; 5 --- very specific (clearly states distinctive details, e.g.\ ``white dog with a long tail'').
  \end{minipage}\\[8pt]}
  {q5}{Q5 (specificity)}
  {27}{28}{29}{30}{31}{32}

\StudyFig{%
  \begin{minipage}{0.9\textwidth}\small
  \textbf{Q6 (confidence).} \textbf{How confident are you that you understand which feature this explanation shows?}
  \\ \emph{Response scale (1--5):} 1 --- not at all confident; 2 --- slightly confident; 3 --- moderately confident; 4 --- confident; 5 --- very confident.
  \end{minipage}\\[8pt]}
  {q6}{Q6 (confidence)}
  {33}{34}{35}{36}{37}{38}

\end{document}